%% file: main.tex
\documentclass[letterpaper, 10 pt, conference]{ieeeconf}  

\IEEEoverridecommandlockouts                              

\usepackage{amsmath,amsfonts}
\usepackage{amssymb}

\usepackage[dvipsnames]{xcolor}
\usepackage{colortbl}

\usepackage{array}
\usepackage{textcomp}
\usepackage{stfloats}

\usepackage{graphicx}

\usepackage[nocompress]{cite}

\usepackage[utf8]{inputenc} 
\usepackage[T1]{fontenc}    
\usepackage{url}            
\usepackage{booktabs}       
\usepackage{siunitx}        
\usepackage{pifont}         
\usepackage{nicefrac}       
\usepackage{microtype}      
\usepackage{multirow}

\usepackage{threeparttable}
\usepackage{balance}

\makeatletter
\newcommand{\compactsubsection}{%
  \@startsection{subsection}{2}{\z@}%
  {0.55ex}%
  {0.55ex}%
  {\normalfont\normalsize\itshape}}
\makeatother

\newcommand{\cmark}{\textcolor{ForestGreen}{\ding{51}}}
\newcommand{\xmark}{\textcolor{BrickRed}{\ding{55}}}

\makeatletter
\long\def\@makecaption#1#2{%
\ifx\@captype\@IEEEtablestring%
{\footnotesize\noindent\textbf{#1:} #2\par}%
\@IEEEtablecaptionsepspace
\else
\@IEEEfigurecaptionsepspace
\setbox\@tempboxa\hbox{\footnotesize #1.~~ #2}%
\ifdim \wd\@tempboxa >\hsize
\setbox\@tempboxa\hbox{\footnotesize #1.~~ }%
\parbox[t]{\hsize}{\footnotesize \noindent\unhbox\@tempboxa#2}%
\else
\ifcenterfigcaptions \hbox to\hsize{\footnotesize\hfil\box\@tempboxa\hfil}%
\else \hbox to\hsize{\footnotesize\box\@tempboxa\hfil}%
\fi\fi\fi}
\makeatother

\newcommand{\benchname}{FINEST}

\title{\LARGE \bf
\benchname{}: A Benchmark for Submillimeter Robotic Insertion with Exploratory Demonstrations and Force Feedback
}

\input{metadata}
\usepackage{finest-preprint}
\input{frontmatter}

\begin{document}

\bstctlcite{IEEE:BSTcontrol}

\maketitle
\thispagestyle{finestfirst}
\pagestyle{finest}


\input{sections/0_Abstract}
\input{sections/1_Introduction}
\input{sections/2_Related_works}
\input{sections/4_Method}
\input{sections/5_Experiment}
\input{sections/6_Conclusion}

\balance
\bibliographystyle{IEEEtran}
\makeatletter
\let\finest@thebibliography\thebibliography
\renewcommand{\thebibliography}[1]{%
  \finest@thebibliography{#1}%
  \setlength{\baselineskip}{0.985\baselineskip}%
}
\makeatother
\bibliography{references}

\end{document}

%% file: metadata.tex
\newcommand{\FINESTauthornames}{Pengwei Zhang, Weigang Xue, Shangxuan Zhang, Kailin Lyu, Mengyang Li, Yongwei Zhang, Yongen Zhao, Yiman Li, Jiazhe Wei, Xinpan Meng, Zhenghua Ma, Fang Deng, Hao Sun, Ce Hao, Long Cheng}
\newcommand{\FINESTauthors}{%
  Pengwei Zhang\textsuperscript{1,2,3},\quad Weigang Xue\textsuperscript{3},\quad Shangxuan Zhang\textsuperscript{4},\quad Kailin Lyu\textsuperscript{1,3},\quad Mengyang Li\textsuperscript{3}\\[3pt]%
  Yongwei Zhang\textsuperscript{3},\quad Yongen Zhao\textsuperscript{3},\quad Yiman Li\textsuperscript{5},\quad Jiazhe Wei\textsuperscript{3},\quad Xinpan Meng\textsuperscript{1}\\[3pt]%
  Zhenghua Ma\textsuperscript{1},\quad Fang Deng\textsuperscript{5},\quad Hao Sun\textsuperscript{6},\quad Ce Hao\textsuperscript{3,*},\quad Long Cheng\textsuperscript{1,2,*}%
}
\newcommand{\FINESTaffiliations}{%
  \textsuperscript{1}Institute of Automation, Chinese Academy of Sciences\\[1pt]%
  \textsuperscript{2}University of Chinese Academy of Sciences\quad
  \textsuperscript{3}Zhongguancun Academy\\[1pt]%
  \textsuperscript{4}Zhejiang University\quad
  \textsuperscript{5}Beijing Institute of Technology\\[1pt]%
  \textsuperscript{6}Guangzhou Automobile Group Co., Ltd., Guangzhou, Guangdong, China%
}
\newcommand{\FINESTcorrespondence}{\textsuperscript{*}Co-corresponding authors}
\newcommand{\FINESTprojecturl}{https://awilekong.github.io/FINEST-Paper/}
\newcommand{\FINESTdate}{December 2026}

\newcommand{\FINESTinstitutionlogos}{%
  \includegraphics[height=10mm]{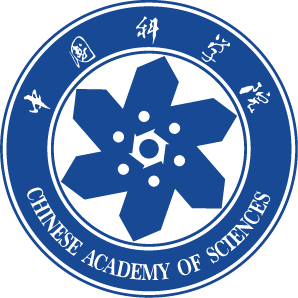}\hspace{4mm}%
  \includegraphics[height=10mm]{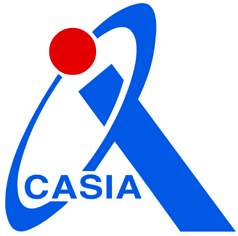}\hspace{4mm}%
  \includegraphics[height=10mm]{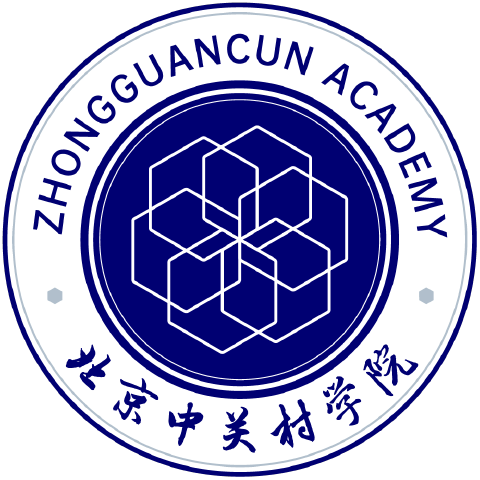}\hspace{4mm}%
  \includegraphics[height=10mm,trim=65bp 32bp 74bp 42bp,clip]{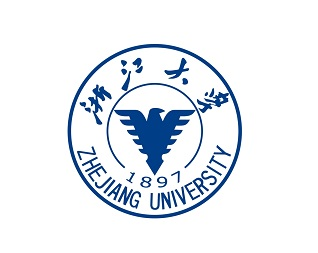}%
}

%% file: frontmatter.tex
\IEEEaftertitletext{%
    \begin{minipage}{\textwidth}
        \centering
        \includegraphics[width=\linewidth]{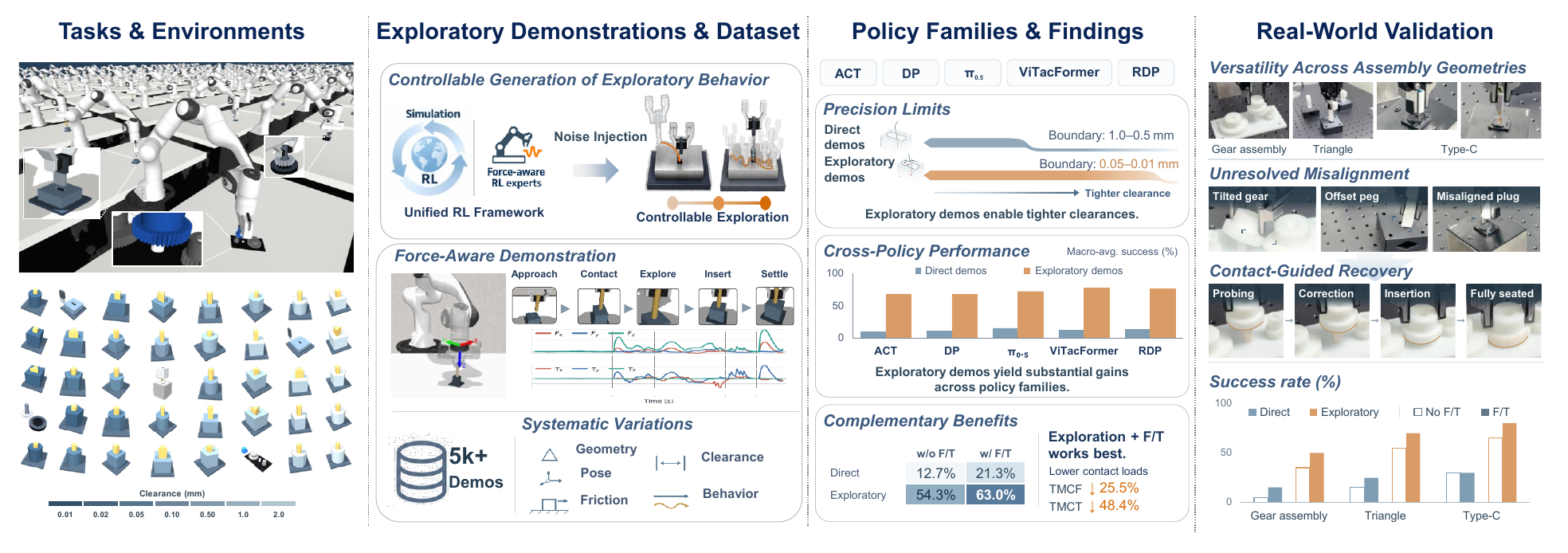}\\[-0.3em]
        \refstepcounter{figure}\label{fig:overview}
        {\footnotesize Fig.~\thefigure. \textbf{Overview of the \benchname{} benchmark.}}
    \end{minipage}%
    \vspace{0.6\baselineskip}%
}

%% file: sections/0_Abstract.tex
\begin{abstract}
Reliable precision insertion becomes increasingly difficult as assembly clearances shrink. Small alignment errors can prevent direct insertion, requiring the robot to explore through contact and refine its alignment. Exploratory demonstrations provide examples of this behavior during training, while force feedback supplies contact information during execution. Yet existing benchmarks do not provide a controlled setting for evaluating their effects. We introduce FINEST, a simulation benchmark that uses a controllable pipeline for generating exploratory demonstrations and a unified force--torque interface to enable this evaluation across diverse insertion tasks and controlled clearances. Experiments show that policies trained on direct-insertion demonstrations degrade sharply at submillimeter clearances. Exploratory demonstrations consistently improve performance across policies, tasks, and clearances, while force feedback provides additional gains and reduces contact loads. Their combination performs best, and the same complementary effect persists in real-robot experiments. These findings show that exploratory demonstrations and force feedback provide distinct and complementary benefits for reliable precision insertion.
\end{abstract}

%% file: sections/1_Introduction.tex
\section{Introduction}
\label{Sec: intro}

Robotic assembly is a fundamental capability in the production of electronic devices, automobiles, and industrial equipment~\cite{assembly_survey,industreal}. Precision insertion is an important assembly operation in which a robot grasps a part, aligns it with a mating hole, and inserts it into the target. Learning-based systems often perform this operation with a visuomotor policy that estimates the hole pose from camera observations and maps the estimate to robot motions~\cite{insertionnet}. Given demonstration trajectories, imitation learning can train such a policy to reproduce the insertion process. Several benchmarks support this training and evaluation. For example, Factory provides contact-rich simulation environments~\cite{factory}, AutoMate extends policy learning to diverse assembly geometries~\cite{automate}, and FMB provides real-robot demonstrations and imitation-learning baselines~\cite{fmb}. These benchmarks have established useful platforms for learning robotic insertion.

However, small-clearance insertion, such as submillimeter peg-in-hole assembly and screw insertion, remains challenging because both visual estimation and robot execution introduce spatial errors. Even after visual alignment, these errors can leave a pose difference between the part and the hole, which we call residual misalignment. Once this misalignment exceeds the assembly clearance, the robot can no longer complete the task through direct alignment and insertion~\cite{vision_touch,inoue_rl,polyfit}. Humans address this problem by probing the contact surface to adjust the insertion pose and by using force changes to infer the relative pose more precisely than vision alone~\cite{tactile_rl}. Although some existing benchmarks include difficult assembly tasks or force signals~\cite{fmb,reassemble}, they do not jointly support controlled exploratory demonstrations and force-aware policy evaluation for small-clearance insertion.

To support policy learning for submillimeter insertion, we develop \textbf{\benchname{}} (\textbf{F}orce-aware \textbf{I}Nsertion with \textbf{E}xploratory \textbf{S}earch \textbf{T}rajectories), a simulation benchmark that contains insertion tasks, a data-collection pipeline, and imitation-learning baselines (Fig.~\ref{fig:overview}). Its task suite covers common peg-in-hole settings, everyday connectors, and industrial gear assemblies. During data collection, \benchname{} simulates the combined effects of camera and motion uncertainty by perturbing the target observations available to an expert policy. This process yields demonstration corpora ranging from direct demonstrations characterized by nominal alignment and insertion to exploratory demonstrations containing probing, correction, withdrawal, and retry. \benchname{} also records wrist-mounted six-axis force--torque measurements and provides them to learned policies during execution. We then train and evaluate representative imitation-learning policies with and without force--torque feedback under the same benchmark settings.

Using \benchname{}, we conduct systematic experiments across insertion tasks, assembly clearances, demonstration types, and sensing modalities. The results reveal a sharp decline in policy performance as assembly clearances tighten. Exploratory demonstrations help mitigate this decline, raising average success rates from $10.3$--$15.5\%$ to $68.1$--$77.7\%$. Force--torque feedback provides complementary benefits, further increasing success by $5$--$11\%$ when paired with exploratory demonstrations. Compared with direct demonstrations without force feedback, combining both also reduces tail mean contact force and torque by $25.5\%$ and $48.4\%$, respectively. Real-robot experiments show that these complementary benefits persist in the real world. Together, these results demonstrate the value of combining exploratory demonstrations with force--torque feedback for reliable submillimeter insertion, and establish \benchname{} as a standardized benchmark for studying these capabilities.

Our contributions are summarized as follows:

\begin{itemize}
    \item We introduce \benchname{}, a simulation benchmark for training and evaluating imitation-learning policies on diverse precision-insertion tasks. Code and documentation are publicly available; dataset release updates are provided on the \href{\FINESTprojecturl}{project website}.
    \item We develop a data-collection pipeline that generates exploratory demonstrations under simulated perception and motion uncertainty and records wrist-mounted six-axis force--torque measurements.
    \item Through systematic simulation and real-robot experiments, we show that exploratory demonstrations and force--torque feedback improve both the success rate and contact loads of submillimeter insertion.
\end{itemize}

%% file: sections/2_Related_works.tex
\section{Related Work}
\label{Sec: related}

\subsection{Benchmarks for Robotic Assembly}

General-purpose manipulation benchmarks have standardized task suites, demonstration datasets, and evaluation protocols across a broad range of skills~\cite{metaworld,rlbench,robomimic,libero,tie2025manual2skill++}, but their tasks are dominated by free-space motion and transient contact, where success depends primarily on following visual trajectories. Assembly-oriented benchmarks address contact more directly. The NIST assembly task boards~\cite{nist_atb} standardize physical tasks and scoring protocols for real-world assembly systems, but prescribe neither training data nor sensing interfaces for learning-based policies. Simulation frameworks such as Factory, IndustReal, and AutoMate~\cite{factory,industreal,automate} provide high-fidelity contact simulation and sim-to-real pipelines for tight-tolerance assembly, yet they center on reward-driven policy optimization and release no demonstration corpora.

Real-robot datasets such as FMB and REASSEMBLE~\cite{fmb,reassemble} provide teleoperated demonstrations and record force--torque signals, with FMB further evaluating force-aware insertion policies. However, neither benchmark explicitly considers exploratory behavior in dataset design or treats it as a controlled factor alongside policy sensing modality and assembly clearance. \benchname{} fills this gap by using target perturbations to generate demonstrations exhibiting different levels of exploratory behavior and evaluating policies with and without wrist force--torque observations across controlled clearances (Table~\ref{tab:bench_compare}).

\input{tables/bench_compare}

\compactsubsection{Demonstration Generation for Policy Learning}

Although human teleoperation remains the dominant collection paradigm for imitation learning~\cite{act,diffusion_policy}, it requires substantial manual effort and is difficult to scale across tasks and operating conditions. To reduce collection cost, MimicGen adapts a small set of human demonstrations to new scene configurations~\cite{mimicgen}, while AutoMate uses reinforcement-learning experts to supervise policy learning across diverse assembly geometries~\cite{automate}. Closest in spirit to our mechanism, DART injects noise into the supervisor's actions so that the resulting demonstrations cover both error states and corrective actions~\cite{dart}. However, these methods focus on scaling data or mitigating compounding errors, without explicitly generating contact-driven exploration~\cite{resip}. They also rely on visual or state-based supervision and omit force feedback, a critical signal for contact-rich manipulation~\cite{forcemimic,manipforce}. In contrast, \benchname{} combines a unified force-aware expert framework with target-pose observation perturbations to generate force-aware demonstrations with controllable levels of force-guided exploration.

\compactsubsection{Force-Aware Policy Learning}

Force and tactile sensing provide direct evidence of contact states invisible to vision. In precision insertion specifically, such signals have been used to guide contact-driven search, residual correction, and recovery~\cite{tactile_rl}. Within policy learning more broadly, existing methods condition policies on wrist force--torque measurements or jointly predict motion and wrench targets~\cite{forcemimic,manipforce,tacdiffusion}, while recent work further explores reactive visual--tactile architectures~\cite{rdp,vitacformer,ftp1} and force-aware vision--language--action models~\cite{restacvla}. However, existing studies use different sensors, mounting configurations, and execution controllers, which makes the reported effects of force feedback difficult to compare across methods. \benchname{} provides a common wrist-mounted six-axis force--torque interface and evaluates matched policy variants with and without force observations under the same tasks, demonstration corpora, and controllers.

%% file: tables/bench_compare.tex
\begin{table}[t]
\centering
\begin{threeparttable}

\caption[Benchmark Comparison.]{\centering\textbf{Benchmark Comparison.}}
\label{tab:bench_compare}

{\scriptsize
\setlength{\tabcolsep}{1.2pt}
\renewcommand{\arraystretch}{1.04}
\begin{tabular*}{\columnwidth}{@{\extracolsep{\fill}}l *{8}{c}@{}}
\toprule
& \multicolumn{2}{c}{\textbf{Task}}
& \multicolumn{2}{c}{\textbf{Evaluation}}
& \multicolumn{4}{c}{\textbf{Data}} \\
\cmidrule(lr){2-3}
\cmidrule(lr){4-5}
\cmidrule(lr){6-9}

\textbf{Benchmark}
& \shortstack{\textbf{Struct.}\\\textbf{var.}}
& \shortstack{\textbf{Ctrl.}\\\textbf{clear.}}
& \shortstack{\textbf{Contact}\\\textbf{load}}
& \shortstack{\textbf{F/T}\\\textbf{fb.}}
& \shortstack{\textbf{Demo}\\\textbf{corpus}}
& \shortstack{\textbf{Ctrl.}\\\textbf{explor.}}
& \shortstack{\textbf{F/T}\\\textbf{record.}}
& \shortstack{\textbf{F/T}\\\textbf{fb.}} \\
\midrule

NIST ATB~\cite{nist_atb}
  & \xmark & \xmark & \xmark & \xmark
  & \xmark & \xmark & \xmark & \xmark \\

Factory~\cite{factory}
  & \cmark & \xmark & \xmark & \xmark
  & \xmark & \xmark & \xmark & \xmark \\

IndustReal~\cite{industreal}
  & \cmark & \xmark & \xmark & \xmark
  & \xmark & \xmark & \xmark & \xmark \\

AutoMate~\cite{automate}
  & \cmark & \xmark & \xmark & \xmark
  & \xmark & \xmark & \xmark & \xmark \\

FMB~\cite{fmb}
  & \cmark & \xmark & \xmark & \cmark
  & \cmark & \xmark & \cmark & \xmark \\

REASSEMBLE~\cite{reassemble}
  & \xmark & \xmark & \xmark & \xmark
  & \cmark & \xmark & \cmark & \cmark \\

\midrule
\textbf{\benchname{}} \textit{(Ours)}
  & \cmark & \cmark & \cmark & \cmark
  & \cmark & \cmark & \cmark & \cmark \\

\bottomrule
\end{tabular*}
}

\begin{tablenotes}[flushleft]
\footnotesize
\item[]
We compare representative existing assembly benchmarks across task design, evaluation,
and data. \textbf{\benchname{}} uniquely provides controlled clearance
variation, contact-load metrics, controllable exploratory demonstrations,
and force feedback during both collection and execution.
\end{tablenotes}

\end{threeparttable}
\vspace{-10pt}
\end{table}

%% file: sections/4_Method.tex
\begin{figure*}[!t]
    \centering
    \includegraphics[width=.9\textwidth]{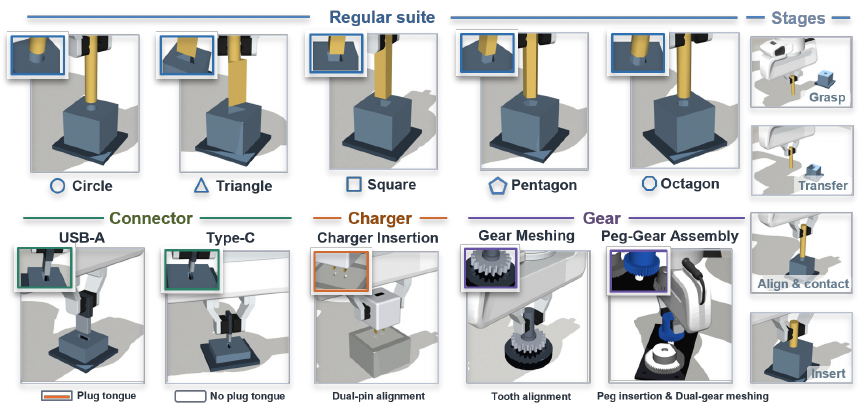}
    \caption{\textbf{\benchname{} task suite and shared grasp-to-assembly stages.}}
    \label{fig:tasks}
\end{figure*}

\section{\benchname{} Benchmark}
\label{Sec: method}

\benchname{} is a simulation benchmark for evaluating contact-rich precision insertion under controlled yet diverse conditions (Fig.~\ref{fig:overview}). The first release comprises 10 tasks organized into four suites spanning canonical peg-in-hole settings, everyday connectors, and industrial gear assemblies, with assembly clearances systematically controlled down to tens of micrometers. Its two central designs address the requirements of exploratory demonstrations and closed-loop force feedback. First, demonstration synthesis based on reinforcement-learning experts with calibrated observation noise produces exploratory behaviors in controllable proportions, yielding corpora that range from direct-insertion-dominant to exploration-rich. Second, wrist-mounted six-axis force--torque sensing is standardized across both demonstration collection and policy execution, making force feedback a controlled experimental variable across tasks and policies.

Building on these components, we construct force-aware demonstration corpora with controllable levels of exploratory behavior and evaluate representative policies under a unified interface. The remainder of this section presents the task suite and variations (Sec.~\ref{Sec: tasks}), the RL-based synthesis of exploratory demonstrations (Sec.~\ref{Sec: demo}), the standardized force-sensing interface (Sec.~\ref{Sec: force}), and the evaluation protocol (Sec.~\ref{Sec: eval}).

\subsection{Task Suite and Variations}
\label{Sec: tasks}

\benchname{} provides a systematic task suite for evaluating precision-insertion policies across diverse geometric structures and contact constraints. Each task spans the complete grasp-to-assembly process, requiring policies to combine visual guidance before contact with closed-loop adaptation under force feedback during assembly. Structured variations in spatial configuration, assembly clearance, and contact dynamics further enable controlled assessment of spatial robustness, assembly precision, and sensitivity to physical interaction conditions.

\textbf{Task Definition.}
Each task in \benchname{} is defined by the tuple $\mathcal{T}=(\mathcal{S},\mathcal{A},\mathcal{P},\mathcal{G},\rho_0,\mathcal{S}_{\mathrm{success}})$. The state space $\mathcal{S}$ includes robot proprioceptive states, object poses, and environmental context; the action space $\mathcal{A}$ consists of continuous control inputs such as joint positions and end-effector delta displacements; and $\mathcal{P}$ denotes the transition dynamics governed by the physics simulator. The goal space $\mathcal{G}$ specifies the intended assembly outcome, while the success set $\mathcal{S}_{\mathrm{success}}\subset\mathcal{S}$ defines task completion based on task-specific assembly conditions, such as insertion depth, connector engagement, or gear meshing. Tasks are initialized by sampling from an initial-state distribution $\rho_0$. Each task is paired with a dataset of expert demonstrations $\mathcal{D}$ synthesized by RL policies, and is further instantiated as a parameterized family $\mathcal{T}_{\theta}$, where $\theta\in\Theta$ modulates scene layout or contact conditions.

\textbf{Task Diversity.}
As illustrated in Fig.~\ref{fig:tasks}, the initial release of \benchname{} comprises 10 tasks organized into four suites that span distinct assembly structures and contact constraints. The Peg-in-Hole suite includes five tasks---Circle, Triangle, Square, Pentagon, and Octagon---named after their peg cross-sections, introducing different rotational symmetries, orientation sensitivities, and contact geometries. The Connector and Charger suites extend the benchmark to everyday plug--socket interfaces through Type-C, USB-A, and charger insertion tasks, which differ in interface geometry, object scale, and grasp and approach requirements. The Gear suite comprises Gear Meshing, in which a gear must be phase-aligned with a toothed boundary and seated into the base, and Peg-Gear Assembly, which requires axial insertion onto a vertical peg while engaging the neighboring gears. These tasks introduce tooth-phase alignment, rotational engagement, and the coupling between axial insertion and gear meshing. Together, the four suites preserve a common grasp-to-assembly formulation while covering diverse mating geometries, symmetry properties, and contact mechanisms.

\textbf{Task Variations.}
\benchname{} introduces structured variations along three complementary dimensions: spatial configuration, assembly clearance, and contact dynamics. Spatial variation is realized by randomizing object poses at episode initialization, altering the geometric context of the complete grasp-to-assembly trajectory while preserving task semantics. The peg-in-hole tasks further vary the per-side clearance as $c\in\{2.0,1.0,0.5,0.1,0.05,0.01\}\,\mathrm{mm}$, producing increasingly tight fits under the same assembly objective. We further randomize the friction coefficients of task assets to vary contact dynamics independently of task geometry. Together, these variations disentangle the effects of spatial configuration, assembly clearance, and contact dynamics, forming a controlled spectrum of insertion difficulty.

\subsection{RL-Based Synthesis of Exploratory Demonstrations}
\label{Sec: demo}

Precision insertion remains partially observable even after coarse visual alignment: occlusion and tight clearances leave residual pose uncertainty that can be resolved only through physical interaction. Geometric planning typically assumes accurate target poses and yields nominal align-and-insert trajectories, while haptic teleoperation cannot systematically control exploratory behavior and is not scalable. We therefore employ force-aware reinforcement learning (RL) experts to synthesize demonstrations and use target-pose observation perturbations to control the balance between direct insertion and force-aware exploration such as probing, local correction, withdrawal, and recovery.

\textbf{Unified RL Expert Training.}
Building on the MJLab framework~\cite{mjlab}, we train task-specific experts using proximal policy optimization (PPO)~\cite{ppo} under an asymmetric actor--critic formulation. An LSTM-based recurrent actor aggregates temporal interaction evidence from proprioception, the observed target assembly pose, and wrist-mounted six-axis force--torque measurements, while the critic receives the full privileged state. All tasks share a unified observation design, action interface, learning algorithm, and reward formulation adapted from the Factory assembly framework~\cite{factory}, differing only in task assets, assembly targets, and success criteria. We retain only successful rollouts, including trajectories that recover from failed contacts or withdrawals before completion.

\textbf{Controllable-Behavior Demonstration Generation.}
Our generation pipeline treats the Gaussian perturbation applied to the target position and orientation observed by the actor as a configurable parameter. Each reported perturbation tuple specifies the standard deviations of the Gaussian noise applied to the target position and orientation, respectively. During RL training and demonstration collection, we systematically vary the noise regime to obtain demonstration datasets spanning a range of perturbation magnitudes. A perturbation is sampled at episode initialization and held fixed throughout the rollout. The zero-noise regime predominantly yields direct alignment and insertion, whereas increasing noise makes geometric observations insufficient for final alignment and requires the actor to exploit contact responses and force--torque feedback. Consequently, force-aware exploration emerges as the behavioral distribution shifts toward probing, local correction, withdrawal, and recovery (Table~\ref{tab:exploration_statistics}). Crucially, no manually designed bias is applied to the actions. All resulting behaviors arise from closed-loop policies optimized for task success.

\textbf{Dataset Construction and Statistics.}
Successful rollouts are grouped by the noise regime of the generating expert and released as separate demonstration corpora. These corpora span compositions ranging from direct-insertion-dominant to exploration-rich across different noise regimes. Policies can therefore be trained on each corpus independently, isolating the effect of demonstration behavior on insertion performance. Table~\ref{tab:demo_stats} summarizes the varied factors, number of retained demonstrations, and total trajectory steps for each task.

\input{tables/demo_stats}

\subsection{Standardized Force Sensing and Policy Interface}
\label{Sec: force}

Reported benefits of force feedback are often entangled with method-specific sensors, mountings, and controllers, making the contribution of the force channel itself difficult to isolate. \benchname{} therefore treats wrist force--torque sensing as a standardized observation interface of the benchmark, shared by demonstration synthesis and policy evaluation.

To reflect common wrist force--torque sensing configurations on real robots, \benchname{} applies a standardized pipeline for wrench acquisition and processing across all tasks. First, raw wrist wrench measurements are acquired through a unified wrist force--torque interface in MuJoCo rather than through task-specific contact sensors. These measurements are transformed into a common world frame to ensure a consistent spatial convention across tasks. At the beginning of each episode, a single-point zero-offset calibration removes constant measurement bias, consistent with the tare procedure commonly applied to physical sensors.

To compensate for gravitational and inertial loads associated with end-effector motion and the payload, we train an MLP-based compensation network offline and apply it across all environments and tasks. This compensation yields a residual wrench signal that primarily reflects contact interactions. Finally, an exponential moving-average filter suppresses high-frequency noise to improve the reliability of the force--torque signal. The processed wrench stream is provided as a standard observation during both RL-based demonstration synthesis and policy execution. Together, these steps establish a unified force--torque interface with consistent sensing and preprocessing across tasks, demonstration synthesis, and policy execution.

\subsection{Evaluation Protocol}
\label{Sec: eval}

The primary evaluation metric in \benchname{} is task success rate. Policies are assessed under a controlled grid of conditions that independently varies the task under controlled assembly clearances, the behavioral composition of the demonstration corpus, and the availability of wrist force--torque observations. This design isolates the respective effects of exploratory demonstrations and closed-loop force feedback under otherwise identical settings.

Success rate alone does not distinguish gentle contact from impact-dominated assembly. \benchname{} therefore reports two complementary contact-load metrics. Over contact timesteps, Tail Mean Contact Force (TMCF) and Tail Mean Contact Torque (TMCT) average the largest 5\% of wrist force and torque magnitudes, respectively. TMCF captures impacts and abnormal force loading, whereas TMCT is more sensitive to edge collisions and tilted jamming; the two are complementary because eccentric contact can produce similar forces with substantially different torques. Both metrics are computed per episode and aggregated over evaluation rollouts.

%% file: tables/demo_stats.tex
\begin{table}[!tb]
\centering
\begin{threeparttable}
\caption[Demonstration Corpus Statistics.]{\centering\textbf{Demonstration Corpus Statistics.}}
\label{tab:demo_stats}
\scriptsize
\setlength{\tabcolsep}{1.2pt}
\renewcommand{\arraystretch}{1.03}
\begin{tabular*}{0.95\columnwidth}{@{\extracolsep{\fill}}lllrr@{}}
\toprule
\textbf{Suite}
& \textbf{Task}
& \textbf{Varied factors}
& \multicolumn{1}{c}{\textbf{Demos}}
& \multicolumn{1}{c}{\textbf{Total steps}} \\
\midrule

\multirow{5}{*}{Peg-in-Hole}
& Circle
& Pos., Fric., Clr., Pert.
& 1,000 & 638,532 \\
& Triangle & Pos., Rot., Fric., Clr., Pert. & 1,000 & 688,321 \\
& Square & Pos., Rot., Fric., Clr., Pert. & 1,000 & 694,395 \\
& Pentagon & Pos., Rot., Fric., Clr., Pert. & 1,000 & 657,760 \\
& Octagon & Pos., Rot., Fric., Clr., Pert. & 1,000 & 731,772 \\

\addlinespace[1.5pt]
\multirow{2}{*}{Connector}
& Type-C
& Pos., Rot., Fric., Pert.
& 500 & 327,671 \\
& USB-A & Pos., Rot., Fric., Pert. & 500 & 301,478 \\

\addlinespace[1.5pt]
Charger
& Charger Insertion
& Pos., Rot., Fric., Pert.
& 500 & 328,502 \\

\addlinespace[1.5pt]
\multirow{2}{*}{Gear}
& Gear Meshing
& Pos., Rot., Fric., Pert.
& 500 & 315,830 \\
& Peg-Gear Assembly & Pos., Rot., Fric., Pert. & 500 & 348,026 \\

\bottomrule
\end{tabular*}

\begin{tablenotes}[flushleft]
\scriptsize
\item[] Pos., Rot., Fric., and Clr. denote variations in initial position, orientation, friction coefficient, and per-side clearance, respectively; Pert. denotes target-pose observation perturbation during corpus generation. Demo counts are retained successful trajectories per task; Total steps is their cumulative trajectory length.
\end{tablenotes}
\end{threeparttable}
\vspace{-0.5\baselineskip}
\end{table}

%% file: sections/5_Experiment.tex
\input{tables/policy_capability}

\section{Experimental Results}
\label{Sec: experiment}

Our experiments are designed to characterize the capability boundaries of current imitation-learning policies and to determine how exploratory demonstrations and force--torque feedback support precision insertion under residual misalignment. We organize the evaluation around four research questions:

\begin{itemize}
\item \textbf{RQ1:} What precision regimes challenge current imitation-learning policies? (Section~\ref{sec:rq1})
\item \textbf{RQ2:} Does target-pose perturbation generate controllable and useful exploration? (Section~\ref{sec:rq2})
\item \textbf{RQ3:} How do exploratory demonstrations and force--torque feedback jointly affect insertion? (Section~\ref{sec:rq3})
\item \textbf{RQ4:} Do these findings persist on real hardware? (Section~\ref{sec:rq4})
\end{itemize}

To answer these questions, we evaluate representative policies under a unified insertion-only protocol while systematically varying task geometry, assembly clearance, demonstration composition, and access to wrist force--torque feedback, and then validate the main findings on a real robot.

\subsection{Experimental Setup}
\label{sec:setup}

\textbf{Policies.}
For the benchmark-wide comparison, we evaluate five policy architectures: ACT~\cite{act}, Diffusion Policy (DP)~\cite{diffusion_policy}, $\pi_{0.5}$~\cite{pi05}, and two force-aware methods, RDP~\cite{rdp} and ViTacFormer~\cite{vitacformer}, which are built on DP and ACT, respectively. The $\pi_{0.5}$ policy is fine-tuned from its pretrained checkpoint, and all methods are trained as single-task specialists. For controlled modality comparisons, we additionally construct force-augmented variants of ACT and DP by concatenating the processed history of six-axis force--torque measurements with the proprioceptive input while keeping all other components unchanged.

\textbf{Common Protocol.}
Although the \benchname{} environments support the complete grasp-to-assembly process, the evaluations reported here deliberately isolate the insertion stage.
To remove the confounding effects of grasp acquisition and object transport, all tasks follow an insertion-only protocol, in which each episode begins with the part securely grasped and the end effector initialized above the mating target. Across all policies, visual observations comprise RGB images from a global camera and a wrist-mounted camera, while proprioceptive inputs consist of the end-effector position and its continuous 6D rotation representation. We standardize the action space as delta end-effector pose commands, which are executed through a Cartesian operational-space torque controller running at 500~Hz. The policy-level control loop operates at 50~Hz, matching the sampling frequency of the demonstration data. When enabled, wrist force--torque inputs follow the interface in Sec.~\ref{Sec: force} and are processed using an exponential moving-average filter with $\alpha=0.25$. For each task and demonstration regime, we train three instances of each policy with different random seeds, each using 100 demonstrations, and evaluate each trained instance over 100 rollouts. We report the mean and 95\% confidence interval across the three training seeds.

\subsection{Policy Capability Boundaries in Precision Insertion (RQ1)}
\label{sec:rq1}

\textbf{Policies trained on Direct demonstrations struggle with precision insertion.}
Table~\ref{tab:policy_capability} compares five policies across ten tasks under two fixed demonstration regimes. Direct demonstrations are generated without target-pose perturbation and therefore mainly contain nominal alignment and insertion. Under this regime, the five policies average only \(10.3\%\) to \(15.5\%\) across the ten tasks, with success rates on Square Peg-in-Hole ranging from \(5.7\%\) to \(9.7\%\). The highest success rate recorded on any task is \(24.3\%\). These results indicate that policies struggle to achieve reliable precision insertion with submillimeter clearances when trained on Direct demonstrations, which do not provide enough corrective experience.

\begin{figure}[!tb]
    \centering
    \setlength{\abovecaptionskip}{2pt}
    \makebox[\columnwidth][c]{\includegraphics[width=0.90\columnwidth]{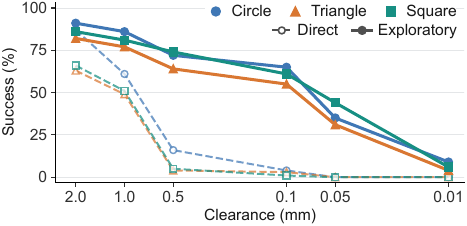}}
    \caption{\textbf{Clearance--geometry interaction for ACT.} Success rates across six per-side clearances (log scale; tighter to the right). Solid/filled and dashed/open curves denote Exploratory and Direct demonstrations.}
    \label{fig:clearance_sweep}
\end{figure}

\textbf{Tighter clearances expose a sharp capability boundary across geometries.}
To further isolate the effect of assembly precision, we conduct an additional clearance sweep on the Circle, Triangle, and Square tasks using ACT, as shown in Fig.~\ref{fig:clearance_sweep}. For every combination of geometry, clearance, and demonstration regime, ACT is trained independently using demonstrations generated at the corresponding clearance, while all other settings are held fixed. With Direct demonstrations, Circle retains higher success rates at wider clearances, but all three geometries show a sharp performance drop between \(c=1.0\,\mathrm{mm}\) and \(c=0.5\,\mathrm{mm}\): success rates fall from \(49\)–\(61\%\) to \(4\)–\(16\%\) and reach \(0\%\) at \(c\leq0.05\,\mathrm{mm}\). Under Exploratory demonstrations, success rates remain at \(55\)–\(65\%\) when \(c=0.1\,\mathrm{mm}\) and \(31\)–\(44\%\) when \(c=0.05\,\mathrm{mm}\), before dropping to \(4\)–\(9\%\) at \(c=0.01\,\mathrm{mm}\). These results locate the capability boundary between \(1.0\) and \(0.5\,\mathrm{mm}\) under Direct demonstrations and between \(0.05\) and \(0.01\,\mathrm{mm}\) under Exploratory demonstrations. These consistent transitions across three geometries reveal a pronounced clearance-dependent limitation of ACT under this protocol.


\subsection{Controllability and Utility of Exploratory Demonstrations (RQ2)}
\label{sec:rq2}

\input{tables/exploration_statistics}

\textbf{Perturbation magnitude systematically controls the prevalence and composition of exploratory behavior.} We use Peg-Gear Assembly as an example to examine how exploratory behavior changes across five levels of target pose perturbation. Using privileged states, we identify probing as contact with lateral or rotational motion but little insertion progress, correction as reduced residual alignment error, withdrawal as reduced insertion depth, and retry as renewed insertion after withdrawal. Table~\ref{tab:exploration_statistics} shows that increasing the perturbation from \((0.0\,\mathrm{mm},0.0^\circ)\) to \((3.0\,\mathrm{mm},2.0^\circ)\) raises the prevalence of exploratory behavior monotonically from \(0.3\%\) to \(67.3\%\). Probing and correction increase to \(50.7\%\) and \(46.2\%\), respectively, while withdrawal and retry increase from \(0.0\%\) to \(27.4\%\) and become more prominent at larger perturbations. This consistent progression shows that perturbation magnitude governs both how frequently exploration occurs and which behaviors it contains.

\begin{figure}[!tb]
    \centering
    \includegraphics[width=0.90\columnwidth,trim=0 0 24bp 0,clip]{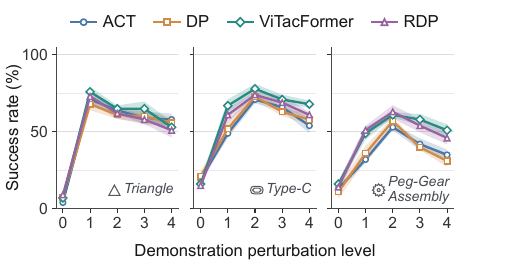}
    \caption{\textbf{Effect of Demonstration Perturbation on Insertion Success.} Levels 0--4 denote $(0,0)$, $(1,0.5)$, $(2,1)$, $(2,1.5)$, and $(3,2)$ in mm/degrees.}
    \label{fig:exploration_performance}
\end{figure}

\textbf{Exploratory demonstrations improve insertion performance across policies, tasks, and clearances, with moderate perturbations yielding the largest gains.} Table~\ref{tab:policy_capability} shows that Exploratory demonstrations raise the ten-task average of every policy from \(10.3\)–\(15.5\%\) under Direct demonstrations to \(68.1\)–\(77.7\%\), corresponding to gains of \(56.8\)–\(65.4\) percentage points. Fig.~\ref{fig:clearance_sweep} shows that this advantage persists across clearances, with Exploratory demonstrations outperforming Direct demonstrations at all six clearances for all three geometries. Fig.~\ref{fig:exploration_performance} further isolates perturbation magnitude by training four policies on five equal-sized demonstration corpora for Triangle, Type-C, and Peg-Gear Assembly while holding all other settings fixed. Every nonzero perturbation outperforms the unperturbed baseline, yielding gains of \(19\) to \(69\) percentage points. However, the benefit does not increase monotonically with perturbation magnitude. Specifically, all four policies achieve their highest success rates at \((1.0\,\mathrm{mm},0.5^\circ)\) on Triangle and at \((2.0\,\mathrm{mm},1.0^\circ)\) on Type-C and Peg-Gear Assembly. Beyond these moderate settings, success rates decline but remain above the unperturbed baseline. This decline likely reflects the greater trajectory variability induced by stronger perturbations, which makes the exploratory behaviors in the demonstrations harder to learn consistently. Despite this nonmonotonic trend, the gains observed across policies, tasks, and clearances show that exploratory behavior in the training demonstrations substantially improves the reliability of precision insertion policies.

\raggedbottom
\subsection{Joint Effects of Exploratory Demonstrations and Force Feedback (RQ3)}
\label{sec:rq3}

\begin{figure}[!tb]
    \centering
    \setlength{\abovecaptionskip}{0pt}
    \includegraphics[width=\columnwidth]{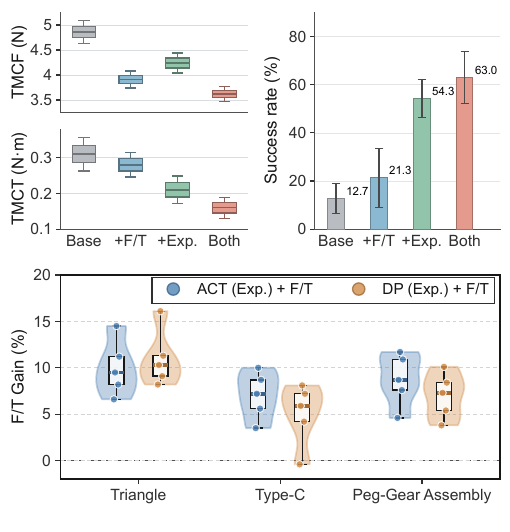}
    \caption{\textbf{Complementary effects of exploratory demonstrations and force--torque feedback.} Top: a \(2\times2\) ACT ablation on Peg-Gear Assembly compares TMCF/TMCT distributions (left) and mean success rates with 95\% confidence intervals (right) for Direct versus Exploratory demonstrations, with and without F/T feedback. Bottom: success-rate gains from adding F/T feedback to ACT and DP trained on Exploratory demonstrations across three tasks, relative to the corresponding no-F/T variants. Boxes show medians and IQRs; bottom-panel whiskers span the displayed range.}
    \label{fig:joint_ablation}
\end{figure}

\textbf{Exploratory demonstrations and force--torque feedback provide complementary benefits.}
Fig.~\ref{fig:joint_ablation} evaluates their joint effects through a \(2\times2\) ablation on ACT for Peg-Gear Assembly, varying the demonstration regime and the availability of wrist F/T feedback while holding all other settings fixed. Exploratory demonstrations account for most of the success improvement, increasing the mean success rate from \(12.7\%\) to \(54.3\%\) without F/T feedback and from \(21.3\%\) to \(63.0\%\) with F/T feedback. F/T feedback provides a consistent additional gain across regimes, increasing mean success by \(8.6\) percentage points under Direct demonstrations and \(8.7\) percentage points under Exploratory demonstrations; combining both achieves the highest mean success rate of \(63.0\%\). Relative to the Base condition, the combined setting also reduces TMCF and TMCT by \(25.5\%\) and \(48.4\%\), respectively, indicating that higher success is accompanied by lower contact loads. The bottom panel shows that this F/T benefit extends to both ACT and DP across Triangle, Type-C, and Peg-Gear Assembly, with mean gains of \(5\) to \(11\) percentage points under Exploratory training. These results indicate complementary roles: Exploratory demonstrations provide examples of contact-guided correction during training, while F/T feedback supplies the online interaction evidence needed to execute these corrections.

\subsection{Real-World Validation (RQ4)}
\label{sec:rq4}

\begin{figure}[!tb]
    \centering
    \includegraphics[width=.57\columnwidth]{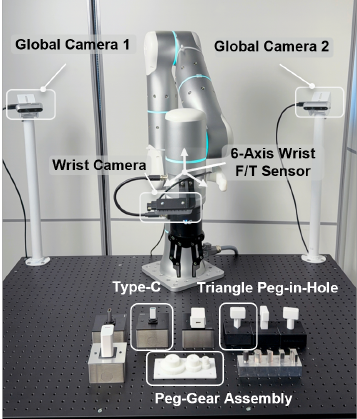}
    \caption{\textbf{Real-robot experimental setup and evaluation tasks.} Experiments are conducted on a Flexiv Rizon 4s robot equipped with a six-axis wrist force--torque sensor. The evaluated tasks are Triangle, Type-C, and Peg-Gear Assembly.}
    \label{fig:real_setup}
\end{figure}

\textbf{Real-Robot Setup.}
We evaluate ACT on three real-world insertion tasks using a Flexiv Rizon 4s robot equipped with a six-axis wrist F/T sensor. As shown in Fig.~\ref{fig:real_setup}, the tasks are Triangle with a clearance of \(0.5\,\mathrm{mm}\), Type-C, and Peg-Gear Assembly. The policy interface, demonstration budget, and training procedure match those used in simulation, while each configuration is evaluated over 20 real-robot trials. Direct demonstrations are collected under nominal insertion conditions, whereas Exploratory demonstrations are collected with deliberately introduced pose offsets that elicit probing, correction, withdrawal, and retry before successful insertion.

\input{tables/joint_sim_real}

\textbf{The benefits of exploratory demonstrations and force--torque feedback persist in the real world.}
Table~\ref{tab:joint_sim_real} repeats the \(2\times2\) ablation from Sec.~\ref{sec:rq3} across the three real-world tasks. Relative to Direct demonstrations without F/T feedback, Exploratory demonstrations alone increase the average success rate by \(35.0\) percentage points, whereas F/T feedback alone provides a gain of \(6.7\) percentage points. The contribution of F/T feedback increases to \(15.0\) percentage points when paired with Exploratory demonstrations, bringing the average success rate to \(66.7\%\) and producing the best result on every task. Complementary benefits therefore persist on real hardware across all three tested tasks.

%% file: tables/policy_capability.tex
\begin{table*}[!t]
\centering
\begin{threeparttable}
\caption[Task Success Rates under Two Demonstration Regimes.]{\centering\textbf{Task Success Rates (\%) under Two Demonstration Regimes.}}
\label{tab:policy_capability}
\begingroup
\fontsize{8}{9}\selectfont
\setlength{\tabcolsep}{1pt}
\renewcommand{\arraystretch}{1.20}
\newcommand{\rqoneResult}[2]{%
  \mbox{\makebox[1.15em][r]{#1}\hspace{0.7pt}%
  {\fontsize{7}{8}\selectfont$\pm$\hspace{0.7pt}\makebox[1.55em][l]{#2}}}}
\newcommand{\rqoneAvg}[1]{#1}
\newcommand{\rqoneAvgExplor}[1]{\textbf{#1}}
\newcommand{\rqoneSub}[1]{{\fontsize{7.5}{8.5}\selectfont #1}}
\newdimen\rqoneTableWidth
\newdimen\rqoneResultWidth
\rqoneTableWidth=\textwidth
\rqoneResultWidth=\dimexpr(\rqoneTableWidth-35pt-65pt-14\tabcolsep-16pt)/10\relax
\begin{tabular}{@{}>{\raggedright\arraybackslash}m{35pt}>{\raggedright\arraybackslash}m{65pt}*{4}{>{\centering\arraybackslash}m{\rqoneResultWidth}>{\centering\arraybackslash}m{\rqoneResultWidth}@{\hspace{4pt}}}>{\centering\arraybackslash}m{\rqoneResultWidth}>{\centering\arraybackslash}m{\rqoneResultWidth}@{}}
\toprule
\multirow{2}{*}{\textbf{Suite}} & \multirow{2}{*}{\textbf{Task}}
& \multicolumn{2}{c}{\textbf{ACT}}
& \multicolumn{2}{c}{\textbf{DP}}
& \multicolumn{2}{c}{\boldmath$\pi_{0.5}$}
& \multicolumn{2}{c}{\textbf{ViTacFormer}}
& \multicolumn{2}{c}{\textbf{RDP}} \\
\cmidrule(lr){3-4}\cmidrule(lr){5-6}\cmidrule(lr){7-8}\cmidrule(lr){9-10}\cmidrule(lr){11-12}
& & \rqoneSub{Direct} & \rqoneSub{Explor.}
& \rqoneSub{Direct} & \rqoneSub{Explor.}
& \rqoneSub{Direct} & \rqoneSub{Explor.}
& \rqoneSub{Direct} & \rqoneSub{Explor.}
& \rqoneSub{Direct} & \rqoneSub{Explor.} \\
\midrule
\multirow{5}{*}{\shortstack[l]{Peg-in-\\Hole}} & Circle & \rqoneResult{17.3}{10.3} & \rqoneResult{71.0}{9.0} & \rqoneResult{15.7}{5.2} & \rqoneResult{72.7}{10.3} & \rqoneResult{20.7}{10.0} & \rqoneResult{76.0}{7.5} & \rqoneResult{19.3}{12.3} & \rqoneResult{90.0}{5.0} & \rqoneResult{22.3}{10.3} & \rqoneResult{81.7}{3.8} \\
 & Triangle & \rqoneResult{3.7}{6.3} & \rqoneResult{64.7}{10.0} & \rqoneResult{6.7}{8.7} & \rqoneResult{59.3}{11.7} & \rqoneResult{12.7}{11.7} & \rqoneResult{67.7}{12.3} & \rqoneResult{6.7}{8.7} & \rqoneResult{75.7}{3.8} & \rqoneResult{9.3}{8.7} & \rqoneResult{74.0}{6.6} \\
 & Square & \rqoneResult{6.3}{3.8} & \rqoneResult{75.7}{10.0} & \rqoneResult{5.7}{5.2} & \rqoneResult{72.7}{10.3} & \rqoneResult{9.7}{3.8} & \rqoneResult{78.3}{6.3} & \rqoneResult{6.3}{11.2} & \rqoneResult{80.0}{6.6} & \rqoneResult{9.7}{3.8} & \rqoneResult{78.3}{8.7} \\
 & Pentagon & \rqoneResult{3.7}{6.3} & \rqoneResult{78.7}{11.7} & \rqoneResult{6.7}{3.8} & \rqoneResult{77.7}{9.4} & \rqoneResult{13.0}{9.9} & \rqoneResult{81.7}{3.8} & \rqoneResult{8.7}{3.8} & \rqoneResult{90.0}{5.0} & \rqoneResult{13.0}{7.5} & \rqoneResult{92.0}{6.6} \\
 & Octagon & \rqoneResult{5.0}{2.5} & \rqoneResult{53.7}{9.4} & \rqoneResult{4.3}{10.3} & \rqoneResult{55.7}{8.0} & \rqoneResult{5.7}{6.3} & \rqoneResult{62.3}{10.3} & \rqoneResult{11.3}{7.6} & \rqoneResult{66.0}{5.0} & \rqoneResult{15.0}{9.0} & \rqoneResult{58.0}{9.0} \\
\midrule
\multirow{2}{*}{Connector} & Type-C & \rqoneResult{19.3}{6.3} & \rqoneResult{70.7}{8.7} & \rqoneResult{20.7}{8.7} & \rqoneResult{72.3}{7.6} & \rqoneResult{24.3}{10.0} & \rqoneResult{78.3}{6.3} & \rqoneResult{16.0}{7.5} & \rqoneResult{78.3}{11.2} & \rqoneResult{14.7}{3.8} & \rqoneResult{80.7}{11.2} \\
 & USB-A & \rqoneResult{14.0}{6.6} & \rqoneResult{69.0}{5.0} & \rqoneResult{12.7}{8.0} & \rqoneResult{71.0}{5.0} & \rqoneResult{16.0}{7.5} & \rqoneResult{73.3}{7.6} & \rqoneResult{16.0}{7.5} & \rqoneResult{73.0}{9.9} & \rqoneResult{11.0}{7.5} & \rqoneResult{79.7}{10.0} \\
\midrule
Charger & \mbox{Charger Insertion} & \rqoneResult{7.3}{5.2} & \rqoneResult{79.0}{11.4} & \rqoneResult{9.7}{6.3} & \rqoneResult{73.7}{8.0} & \rqoneResult{13.0}{7.5} & \rqoneResult{80.0}{6.6} & \rqoneResult{6.7}{3.8} & \rqoneResult{88.3}{8.7} & \rqoneResult{9.3}{6.3} & \rqoneResult{84.3}{10.3} \\
\midrule
\multirow{2}{*}{Gear} & Gear Meshing & \rqoneResult{13.7}{11.2} & \rqoneResult{66.0}{10.8} & \rqoneResult{17.3}{8.0} & \rqoneResult{70.0}{2.5} & \rqoneResult{18.7}{6.3} & \rqoneResult{65.7}{8.0} & \rqoneResult{15.3}{3.8} & \rqoneResult{73.0}{7.5} & \rqoneResult{18.7}{8.7} & \rqoneResult{70.3}{7.6} \\
 & \mbox{Peg-Gear Assembly} & \rqoneResult{12.7}{3.8} & \rqoneResult{55.0}{10.8} & \rqoneResult{12.3}{8.0} & \rqoneResult{55.7}{10.3} & \rqoneResult{21.3}{11.2} & \rqoneResult{59.3}{6.3} & \rqoneResult{16.0}{5.0} & \rqoneResult{62.3}{8.0} & \rqoneResult{13.7}{3.8} & \rqoneResult{66.7}{9.4} \\
\midrule
\multicolumn{2}{l}{\textbf{Overall avg.}} & \rqoneAvg{10.3} & \rqoneAvgExplor{68.4} & \rqoneAvg{11.2} & \rqoneAvgExplor{68.1} & \rqoneAvg{15.5} & \rqoneAvgExplor{72.3} & \rqoneAvg{12.2} & \rqoneAvgExplor{77.7} & \rqoneAvg{13.7} & \rqoneAvgExplor{76.6} \\
\bottomrule
\end{tabular}
\endgroup
\begin{tablenotes}[flushleft]
\footnotesize
\item[] Entries are mean $\pm$ 95\% confidence intervals over three training seeds
(100 evaluation rollouts per seed; 100 demonstrations per task and regime).
Direct/Explor.\ denote direct-dominant/exploratory demonstrations.
Overall avg.\ is the ten-task macro-average; Explor.\ averages are bold.
Peg-in-Hole tasks use a per-side clearance of $c=0.5\,\mathrm{mm}$.
\end{tablenotes}
\end{threeparttable}
\end{table*}

%% file: tables/exploration_statistics.tex
\begin{table}[!tb]
\centering
\begin{threeparttable}
\caption[Exploratory behaviors under pose perturbations.]{\centering\textbf{Exploratory Behaviors under Pose Perturbations.}}
\label{tab:exploration_statistics}
\begingroup
\footnotesize
\setlength{\tabcolsep}{1.2pt}
\renewcommand{\arraystretch}{1.12}
\newcommand{\behaviorHead}[1]{{\fontsize{7.4}{8}\selectfont\textbf{#1}}}
\begin{tabular*}{0.94\columnwidth}{@{\extracolsep{\fill}}c*{4}{S[table-format=2.1]}@{}}
\toprule
\multirow{2}{*}{\shortstack{\textbf{Pose perturb.}\\$(\mathrm{mm},{}^\circ)$}}
  & \multicolumn{4}{c}{\textbf{Behavior prevalence} (\%)} \\
\cmidrule(lr){2-5}
  & \multicolumn{1}{c}{\behaviorHead{Exploratory}}
  & \multicolumn{1}{c}{\behaviorHead{Probing}}
  & \multicolumn{1}{c}{\behaviorHead{Correction}}
  & \multicolumn{1}{c}{\behaviorHead{Withdrawal--retry}} \\
\midrule
$(0.0,\,0.0)$ &  0.3 &  0.0 &  0.3 &  0.0 \\
$(1.0,\,0.5)$ & 19.7 & 14.6 & 11.8 &  2.9 \\
$(2.0,\,1.0)$ & 35.4 & 26.8 & 23.7 &  7.6 \\
$(2.0,\,1.5)$ & 51.9 & 39.1 & 35.6 & 15.8 \\
$(3.0,\,2.0)$ & 67.3 & 50.7 & 46.2 & 27.4 \\
\bottomrule
\end{tabular*}
\endgroup

\begin{tablenotes}[flushleft]
\scriptsize
\item[]
Values are percentages of analyzed time steps on Peg-Gear Assembly.
Behavior labels are non-exclusive; Exploratory denotes their union.
Perturbation tuples list the position and orientation components in millimeters and degrees, respectively.
\end{tablenotes}

\end{threeparttable}
\end{table}

%% file: tables/joint_sim_real.tex
\begin{table}[!tb]
\centering
\begin{threeparttable}
\caption[Real-World Task Success Rates (\%).]{\centering\textbf{Real-World Task Success Rates (\%).}}
\label{tab:joint_sim_real}

\begingroup
\footnotesize
\setlength{\tabcolsep}{2.4pt}
\renewcommand{\arraystretch}{1.12}
\begin{tabular*}{0.9\columnwidth}{@{\extracolsep{\fill}}lccccc@{}}
\toprule
\textbf{Demo. regime} & \textbf{F/T} & \textbf{Triangle} & \textbf{Type-C} & \textbf{Peg-Gear} & \textbf{Avg.} \\
\midrule
\multirow{2}{*}{Direct}
& \ding{55}
& 15
& 30
& 5
& 16.7 \\
& \ding{51}
& 25
& 30
& 15
& 23.3 \\
\addlinespace[2pt]
\multirow{2}{*}{Exploratory}
& \ding{55}
& 55
& 65
& 35
& 51.7 \\
& \ding{51}
& \textbf{70}
& \textbf{80}
& \textbf{50}
& \textbf{66.7} \\
\bottomrule
\end{tabular*}
\endgroup

\begin{tablenotes}[flushleft]
\scriptsize
\item[] F/T denotes policy access to wrist force--torque observations (\ding{51}: enabled; \ding{55}: disabled). Values are success rates over 20 real-robot trials per task and configuration. Peg-Gear denotes Peg-Gear Assembly; Avg. is the unweighted task mean. Column-best values are bold.
\end{tablenotes}

\end{threeparttable}
\end{table}

%% file: sections/6_Conclusion.tex
\section{Conclusion}
\label{Sec: conclusion}

This paper introduced \benchname{}, a simulation benchmark for systematically studying precision insertion across task geometries, assembly clearances, demonstration behaviors, and force--torque sensing. Experiments show that policies trained on Direct demonstrations struggle at submillimeter clearances and encounter a sharp capability boundary as clearance tightens. Target-pose perturbation provides a controllable means of increasing both the prevalence and composition of exploratory behavior in demonstrations. Across five policies, training on Exploratory demonstrations raises ten-task average success rates from \(10.3\)–\(15.5\%\) to \(68.1\)–\(77.7\%\), with moderate perturbations producing the largest gains.

Force--torque feedback provides complementary contact information during execution, further improving success and reducing contact loads when combined with Exploratory demonstrations. The same complementary pattern persists across three real-robot tasks. Together, these findings show that reliable precision insertion at tight clearances benefits from exploratory experience during training and contact feedback during execution, while \benchname{} provides a controlled platform for developing and evaluating these capabilities.